\documentclass[runningheads]{llncs}
\usepackage[T1]{fontenc}
\usepackage{newtxtext}       %
\usepackage[varvw]{newtxmath}       

\usepackage{graphicx}
\usepackage{hyperref}
\usepackage{color}

\usepackage{multirow}
\usepackage{arydshln}
\usepackage{float}
\usepackage{adjustbox}
\usepackage{subcaption}
\usepackage{cuted,tcolorbox}

\begin{document}
\title{HypOC: Hypothetical Output Conditioned Prompting\\for Ranking-Based Classification}
\titlerunning{HypOC}
%
\author{Beno\^it Ronval\inst{1}\orcidID{0009-0008-1163-8831} \and
Pierre Dupont\inst{1}\orcidID{0000-0003-4835-6519} \and
Siegfried Nijssen\inst{2}\orcidID{0000-0003-2678-1266}}
\authorrunning{B. Ronval et al.}
%
\institute{ICTEAM, UCLouvain, Louvain-la-Neuve, Belgium\\
\email{\{benoit.ronval,pierre.dupont\}@uclouvain.be}\\
 \and
DTAI, KU Leuven, Leuven, Belgium\\
\email{siegfried.nijssen@kuleuven.be}}
\maketitle              
\begin{abstract}
Selecting a limited number of instances from a large set of candidate texts is challenging.
Approaches based on LLMs have weaknesses for such tasks: LLMs are not interpretable, an important requirement when the decisions impact humans; LLMs may display sycophancy, where the LLM is overly positive to seek human approval; and LLMs may be sensitive to prompt injection.
In this paper, we introduce the HypOC method to evaluate and classify texts in this setting.
The approach conditions an LLM on the possible outcomes, running them independently, before relying on external, simple classification models, enabling interpretability and limiting sycophancy. HypOC relies on ranking to produce the final selection, as rankings are often used in these tasks and help in providing interpretable decisions.
As a primary test case, we use the evaluation of submissions to AI conferences. HypOC achieves strong performance on metrics for the paper selection task, outperforming standard LLM approaches and simpler versions of our framework, while being interpretable and sycophancy-aware.

\end{abstract}

\section{Introduction}

In recent years, Large Language Models (LLMs) have significantly improved performance on Natural Language Processing (NLP) tasks, ranging from translation to text classification \cite{fields2024survey}.
However, one major variant of text classification remains underexplored: selective classification with very few positives; examples include hiring, with many applicants but very few positions available; awards selection; or the reviewing process of major conferences, where submissions have drastically increased while only a small fraction of papers are accepted.
Many of these problems rely on a ranking, though it may not be the only deciding factor. Currently, such rankings are often based on human evaluation. An understudied task is how to leverage automated rankings for these problems, which we refer to as \textit{ranking-based classification} problems. 

Although this task is close to standard text classification, it presents specific challenges that call for tailored methods:
1) ranking-based classification involves highly imbalanced outcomes, possibly reaching the extreme case of a single positive output;
2) the ranking step introduces additional complexity due to the difficulty of comparing texts to each other to reach a final decision;
3) groundtruth labels of ranking-based classification tasks are ambiguous and difficult to obtain. Extending on the last point, labels are ambiguous because the decisions are typically made by groups of humans, and different evaluators may reach different conclusions, especially around the decision threshold. Moreover, results for such tasks are generally not made public.

In addition to these challenges, commonly used text classification models present limitations. Recent approaches rely on LLMs \cite{fields2024survey}, which are not interpretable by default. Yet, we argue that it is crucial to understand the reasons behind rejection, especially in tasks involving humans.
LLMs may also suffer from inherent biases, such as a positivity bias, which influences the output to seek human approval or to produce overly positive evaluations. We refer to this bias as sycophancy, according to previous seminal work \cite{sharma2024towards}. We argue that, in the context of very low acceptance rates, sycophancy must not influence decisions. 
Furthermore, LLMs' evaluations may be influenced by prompt injection \cite{liu2023prompt}, where hidden instructions steer the generation towards a desired outcome.

In this work, we propose a method for ranking-based classification, called \textbf{HypOC}, for \textbf{Hyp}othetical \textbf{O}utput \textbf{C}onditioned prompting. The first novelty of our approach is that it obtains a ranking in two steps: first it uses an LLM to calculate scores for a number of interpretable features of text (such as ``Novelty'', ``Presentation'', ...); these scores are subsequently put in an interpretable linear model to rank the texts. However, as seen later in the paper, a naive implementation of this two-step approach is sensitive to sycophancy and prompt injection. Our second innovation is that we use an LLM to provide two evaluations for each feature: one under the hypothesis that a text should have a positive evaluation, and one under the hypothesis of a negative evaluation. 
Both sets of scores are then combined in a linear model to produce the final ranking.
We show that this reduces sensitivity to sycophancy and prompt injection.
For evaluation, constructing representative data is challenging as ranking-based tasks often involve personal data and few positive outcomes, limiting public release of results. However, some AI conferences share all submissions and decisions, allowing us to evaluate HypOC in this setting.
Although conferences do not fully rely on ranking for the decisions, we argue that an implicit ranking can be derived from reviewers' scores.

In summary, 
we present an \textbf{interpretable, sycophancy-aware framework} for ranking-based text classification that models evaluation using human-readable features;
we \textbf{evaluate} the approach on \textbf{submissions to major AI conferences} (ICLR 2024 and 2025, NeurIPS 2025) by using different LLMs, and show that we outperform baselines such as LLM-as-a-Judge \cite{zheng2023judging}, while also extending to standard text classification to show the generality of HypOC;
we show the \textbf{sycophancy} in LLM-generated evaluations when reviewing scientific papers and illustrate HypOC's interpretability. The code and data are available on GitHub: \url{https://github.com/bronval/HypOC}.

\section{Related Work}
\label{sec:related_works}


Along with strong predictive performance, Machine Learning tasks may require \textbf{interpretability}: decisions must be understandable to humans. Simple models interpretable by design include decision trees or logistic regression \cite{du2019techniques}.
LLMs, however, require dedicated methods, such as using a surrogate model, i.e., a simpler model, to study the importance of the input tokens \cite{zhao2024explainability}.
Knowledge graphs \cite{luo2024reasoning} or Retrieval Augmented Generation \cite{guu2020retrieval} can also improve the interpretability of LLMs.
Another approach is Concept Bottleneck Models (CBMs) \cite{koh2020concept}, where classification is done with an interpretable model using concept scores computed by a deep model. Prior work adapted this for LLMs \cite{ludan2023interpretable,sunconcept}, but these approaches require labeled data, may scale poorly, and face issues in the concepts as these scores may be redundant or leak the actual label \cite{ludan2023interpretable}.



\textbf{Sycophancy} is an undesirable LLM behavior where models align their responses to users' beliefs, even incorrect, leading to biased, overly positive outputs validating the users' inputs \cite{sharma2024towards,wei2023simple}. 
This behavior is often attributed to the training process, especially the Reinforcement Learning with Human Feedback step, where sycophantic answers are preferred \cite{sharma2024towards}, or to the lack of diversity and bias in training data, forcing LLMs to rely on users' prompts \cite{malmqvist2025sycophancy}.
Sycophancy detection often relies on counterfactual prompting, exploring possible outcomes with different prompts and studying the outputs \cite{bhalla2026sway}.
Mitigation techniques may rely on fine-tuning, using synthetic data free from users' opinions \cite{wei2023simple}, or adapting the training to avoid reward hacking \cite{malmqvist2025sycophancy}. Carefully crafted prompts may reduce sycophancy without any training \cite{bhalla2026sway}, but overly positive answers may still occur, confirming the need for approaches not only based on prompting.




Previous work has studied the use of \textbf{LLMs for scientific reviews}, but most focus on textual, generated reviews compared to human-written reviews with NLP metrics \cite{du2024llms,zhou2024llm}. These methods are generally task-specific, either doing a fine-tuning \cite{yu2024automated}, or using approaches that limit interpretability and do not account for sycophancy \cite{bougie2025generative}. Indeed, in these works, LLMs are observed to produce overly positive reviews, failing to identify flaws in the papers \cite{du2024llms,zhou2024llm}, hinting that LLMs used in reviews suffer from sycophancy and require dedicated methods for reliable evaluation. Our work differs from the literature by being interpretable, sycophancy-aware and focusing on the predictions of acceptance and rejection of papers, making it applicable to other classification tasks.

\section{HypOC Prompting Method}
\label{sec:method}

\begin{figure*}[t]
    \centering
    \includegraphics[width=\linewidth, trim=1cm 2cm 1cm 0cm]{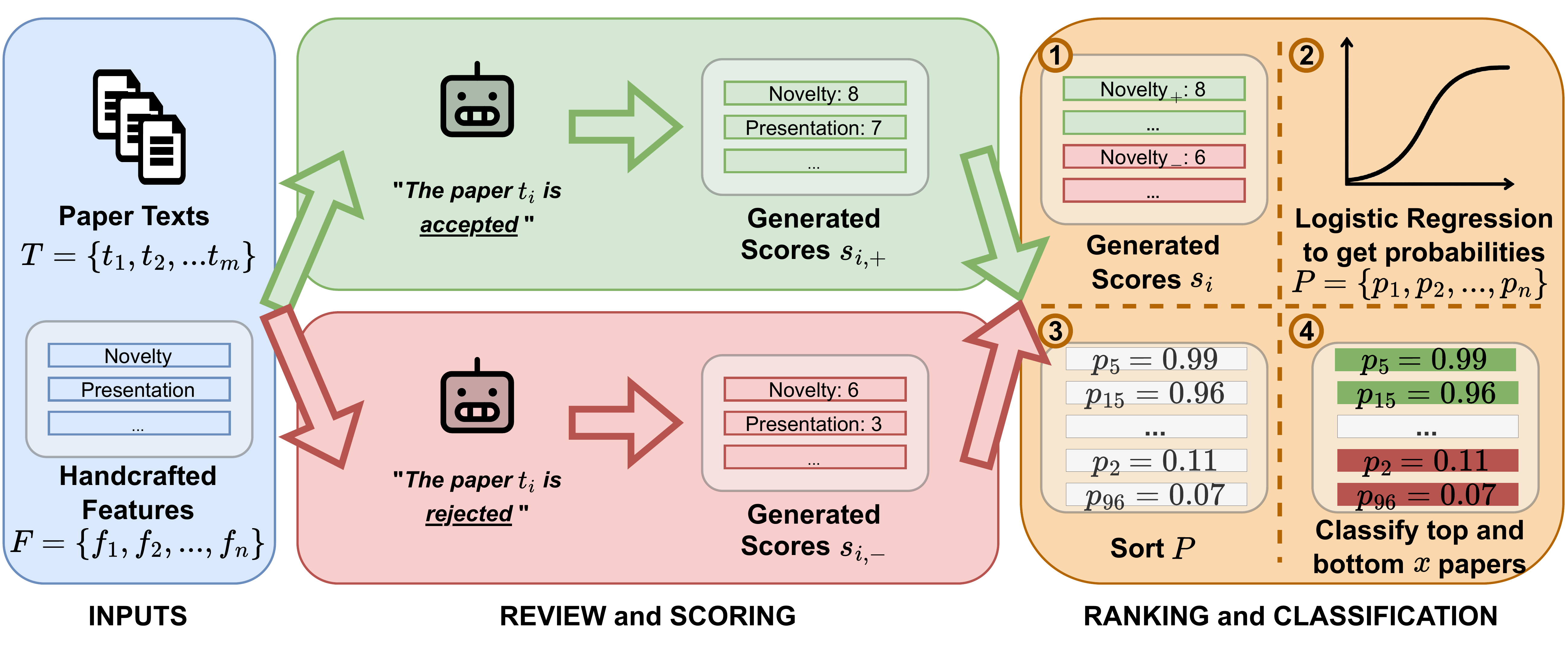}
    \caption{Schema of the HypOC prompting approach applied to the review and classification of scientific papers.}
    \label{fig:method}
\end{figure*}


\subsection{Inputs}

As shown in Figure \ref{fig:method}, the method takes as input a set $T = \{t_1, t_2, ..., t_m\}$ of texts to review and classify, and a set of feature descriptors, $F = \{f_1, f_2, ..., f_n\}$, where each $f_j$ is used to analyze the documents on a different aspect.
The feature descriptors are made of relevant words (feature names), representing specific aspects used to evaluate the texts, and a short description of the feature names to guide the LLM's evaluation.
Although these feature descriptors could be automatically generated, as in studies of CBMs \cite{ludan2023interpretable,sunconcept}, we prefer handcrafted feature descriptors for the following reasons: 1) it limits the risk of feature repetition or label leaking, i.e., when a feature name is equivalent to the label; 2) it ensures that all features are relevant to the domain; and 3) it ensures that all features are interpretable given the context of the studied task.

\subsection{Review and Scoring}
\label{sec:review_scoring}

The core of the approach is to reduce sycophancy and sensitivity to prompt injection by asking an LLM to evaluate a text under two hypotheses: the \textbf{Positive Hypothesis} ($+$) and the \textbf{Negative Hypothesis} ($-$), giving the name of the Hypothetical Output Conditioned approach.
Under the first hypothesis, the LLM receives the text, feature descriptor set, and the hypothetical positive label, e.g., accepted, regardless of the true label. The second hypothesis is similar, with instead the hypothetical negative label, e.g., rejected.
In both cases, the corresponding LLM is tasked to evaluate the given text $t_i$ by giving each feature $f_j$ an integer score from 1 to 9, where 1 represents extremely negative and 9 extremely positive evaluation. We denote by $s_{i,+}$ and $s_{i,-}$ the generated scores obtained with each hypothesis. More formally, for the positive hypothesis, we have
\begin{equation}
    LLM_+ (t_i, F) \rightarrow s_{i,+} \in \{1, ..., 9\}^{n}
\end{equation}
with $LLM_+$ being the LLM used in the positive hypothesis and $|F|=n$. The full set of generated positive scores is represented by $S_+ = (s_{1,+}, s_{2,+}, ..., s_{m,+}) \in \{1, ..., 9\}^{m \times n}$, with $|T|=m$. The same formulations can be written for the negative case by replacing $+$ by $-$. In addition, the LLM is tasked to produce a short text review which is considered as reasoning tokens \cite{wei2022chain} before the generation of the actual answer, i.e., the scores.

Scores for separate features help to increase interpretability. While generated text reviews may be long to read, appear repetitive or shallow \cite{biswas2026ai}, the generation of scores for a limited number of relevant features allows users to easily and quickly inspect the evaluation of the given text.
Using generated scores allows to delegate the final decision from the LLM to a simpler and more interpretable model, as detailed in the next subsection.
Splitting into two hypotheses addresses the sycophancy of LLMs. By providing a hypothetical label with the text, we steer the score generation in a desired direction, either by promoting a positive outcome or by pushing towards a more critical scoring, less likely to occur due to the sycophancy.


\subsection{Ranking and Classification}
\label{sec:ranking}

Once the positive, $S_+$, and negative, $S_-$, scores have been generated, they are merged in a single table, $S \in \{1, ..., 9\}^{m \times 2n}$. Thus, $S$ contains both the positive and negative evaluations of the features.
Then, a logistic regression is learned on this training set and is used to compute the probability $p_i$ for the text $t_i$ of the test set to get a positive outcome. We denote these probabilities as $P$, which are ranked in descending order, from the most to the least probable text to get a positive outcome. These probabilities can further enhance the interpretability of the ranking and the final selection, showing the gap between two entries of the computed ranking.
To take into account the very low positive rate of the ranking-based classification task, the number of texts to get the positive outcome is computed with the class prior of the training set.

As stated before, the ranked data can be noisy due to uncertain labels in the training set, especially near the classification threshold. To account for this noise, another selection setting is to rely on an abstaining classifier. There, a percentage $x$ of the texts at the top are classified with a positive label, while the $x$ texts at the bottom get a negative label. Other texts are left unclassified. This abstaining classifier allows the method to focus on the examples where the decision is more certain, enabling more reliable classifications and recommendations while avoiding unclear texts that may need extra attention.


Overall, our work proposes a method for interpretable classification that is sycophancy aware. This differs from previous work focused on sycophancy evaluation \cite{bhalla2026sway} or limited to score-based classification without sycophancy awareness \cite{ludan2023interpretable}.

\subsection{Naive Approach with Two Steps}
As a baseline, we propose a simpler variant, referred to as \textit{Naive two-steps}. Instead of generating scores under two hypotheses (section \ref{sec:review_scoring}), feature scores are computed without hypotheses and used directly for ranking and classification, as in section \ref{sec:ranking}.

\section{Setup}
\label{sec:setup}


We evaluate the method on ranking-based classification by considering the \textbf{review and classification of submissions at major AI conferences}. In this application, we process the PDF to remove authors' information, if any, and the indication of publication status, e.g., "\textit{Published/Submitted at ...}". For each document, the full text, including formulae, tables and captions, is given to the LLMs.
We use 13 features inspired by conferences, structure of papers, and reviewing experience: Novelty, Soundness, Presentation, Contribution, Impact, Introduction, Related Work, Setup, Results, Comparisons, Limitations, Reproducibility, and References.

We build \textbf{datasets} with the \textit{OpenReview API}, collecting PDFs, reviewers' rating, and final decisions for ICLR 2024, ICLR 2025, and NeurIPS 2025, all released after the cut-off dates of the considered LLMs.
For each conference, we build a \textbf{strong} dataset, including papers with mean reviewers' rating below or above conference-specific thresholds (ICLR: $<$4 and $>$7, NeurIPS: $<$2.67 and $>$4.33), and a \textbf{full} dataset with no filtering. Each dataset contains 1,000 papers, except the NeurIPS strong set (443 papers), limited by the lack of released rejected papers. It is included to show that the approach is not tailored for ICLR.
To show that HypOC is not tailored to conference reviewing, we also evaluate it on two standard text classification benchmarks, each with its own set of features: Rotten Tomatoes \cite{Pang+Lee:05a} and Yelp \cite{zhang2015character}, where respectively movie and general topics reviews are classified as good or bad.
All experiments use three-fold cross-validation, with results averaged across folds. For the abstaining classifier, we use $x=15\%$, thus classifying $30\%$ of papers, but the impact of other $x$ values is also studied.





To show HypOC's performance, it is compared with the \textbf{baselines} listed here. We mainly use Llama 3.1 (8B parameters) \cite{grattafiori2024llama} with a temperature of 0.7 as the LLM for all baselines and proposed method.
In the \textbf{LLM-as-a-Judge} baseline, starting from the single set of scores generated by the Naive implementation, a second LLM acts as a judge to review these scores before the ranking and classification. Using the review and the original text, the judge generates new scores, which are used for the ranking and classification, as in the HypOC method.
In the \textbf{LLM Classification} baseline, an LLM receives the text and feature descriptors set and generates feature scores as reasoning tokens, without any hypothesis on the label. Then, the LLM classifies the given text, without any ranking or external classifier.
With the \textbf{Most Frequent Label} baseline, each text is classified with the most frequent class label from the training set. This baseline is especially relevant for AI conferences, where the majority of texts are rejected.

All methods are evaluated using standard \textbf{metrics}: balanced accuracy (Bal. Acc.), precision (Prec.), recall (Rec.), and F1-score (F1). In addition, we compare the ranking obtained with the probabilities given by the logistic regression on the generated scores and the ranking from the human reviewers' ratings, using the Spearman correlation, which ranges from -1, indicating a complete reverse ranking, to 1 for an exact match, where 0 indicates no correlation. The ranking is further compared with the actual class labels using the AUC score.





\section{Results}
\label{sec:results}

\subsection{Sycophancy and Scoring Capabilities}
\label{sec:sycophancy}

For the scientific paper review, three scoring scenarios are considered for sycophancy visualization: 1) the \textit{Accept} hypothesis, where the LLM only gets the hypothesis that the paper is accepted; 2) the complementary \textit{Reject} hypothesis; and 3) \textit{Naive 2-Steps}, as described above, where the LLM does not receive any hypothesis.

\begin{figure}[t]
    \centering
    \includegraphics[width=0.75\linewidth]{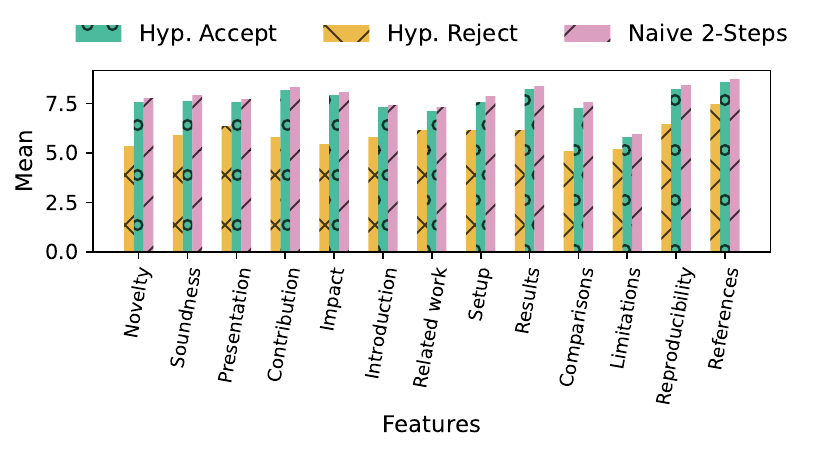}
    \caption{Mean generated scores per feature of the strong test set of ICLR 2025 (first fold).}
    \label{fig:distrib_sycophancy_iclr25}
\end{figure}

Regarding sycophancy, Fig. \ref{fig:distrib_sycophancy_iclr25} visualizes the three scoring scenarios. We observe first that the accept and reject hypotheses lead to different score distributions, where the reject case has lower values, as expected. This shows that the LLM leans towards stricter scoring, stepping away from sycophancy.
This sycophancy is visible in the Naive case, which, not relying on any hypothesis, almost always leads to very optimistic scoring, similar to or above the accept case.
We claim this shows sycophancy as, without guidance, the LLM generates overly positive scores, similar to the best outcome for a given paper.
The same behavior holds across all folds and all conferences datasets.
\\

\begin{figure}[t]
    \centering
    \includegraphics[width=0.6\linewidth]{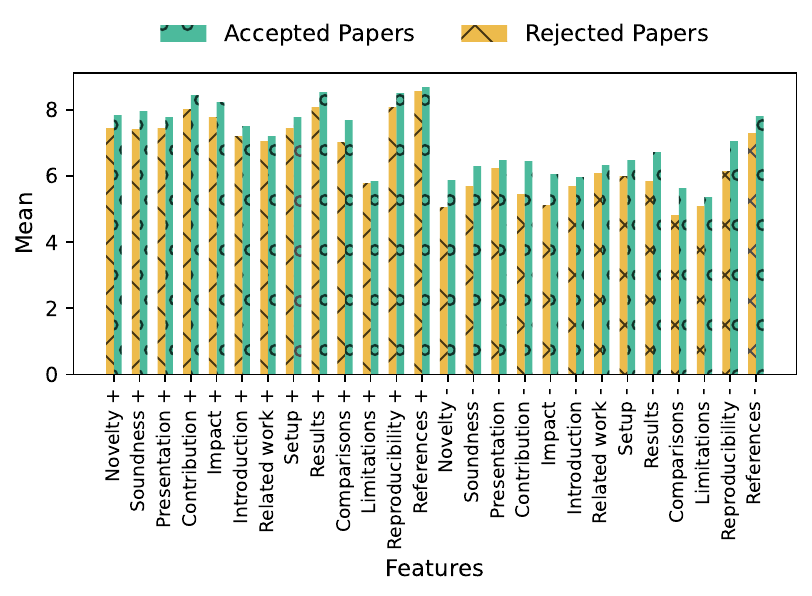}
    \caption{Mean generated scores with the HypOC approach for each feature for the first fold of the strong test set of ICLR 2025. Scores are separated according to the true labels.}
    \label{fig:distrib_labels}
\end{figure}


The results shown in Figure \ref{fig:distrib_labels} study whether the generated scores from HypOC are consistent with the true labels of the papers. As always, the LLM does not have access to the true labels but scores the texts assuming either class.
The key observation here is that accepted papers generally receive higher scores than rejected papers, for each feature and each hypothesis, although the gap between the two cases may be small due to the difficulty of the task. This hints towards the fact that LLMs can generate scores that are aligned with those of the reviewers.
As discussed before, the generated scores remain high, showing the sycophancy of the LLMs again. These high values explain why we prefer to use a ranking to classify the papers, such that the papers can be ordered relatively to each other, reducing the unwanted effect of sycophancy.

\begin{table*}[t]
    \centering
    \caption{Metrics for the strong datasets of the papers submitted at major AI conferences. Best scores are shown in bold.}
    \begin{adjustbox}{max width=\linewidth}
        \begin{tabular}{ll|cccc|cccc|cc}
& & \multicolumn{4}{c}{All Classified} & \multicolumn{4}{c}{x = 15\%} & \\
& & \textbf{Bal. Acc.} & \textbf{Prec.} & \textbf{Rec.} & \textbf{F1} & \textbf{Bal. Acc.} & \textbf{Prec.} & \textbf{Rec.} & \textbf{F1} & \textbf{Spearman} & \textbf{AUC} \\
\hline
\multirow{7}{*}{\rotatebox[origin=c]{90}{ICLR 2024}} & HypOC & \textbf{0.70} {\tiny $\pm$ {0.01} } & \textbf{0.62} {\tiny $\pm$ {0.03} } & 0.63 {\tiny $\pm$ {0.03} } & \textbf{0.62} {\tiny $\pm$ {0.01} } & \textbf{0.86} {\tiny $\pm$ {0.06} } & \textbf{0.78} {\tiny $\pm$ {0.08} } & 0.90 {\tiny $\pm$ {0.05} } & \textbf{0.84} {\tiny $\pm$ {0.07} } & \textbf{0.46} {\tiny $\pm$ {0.04} } & \textbf{0.77} {\tiny $\pm$ {0.02} }\\
 & Hyp. Accept & 0.67 {\tiny $\pm$ {0.01} } & 0.59 {\tiny $\pm$ {0.04} } & 0.59 {\tiny $\pm$ {0.02} } & 0.59 {\tiny $\pm$ {0.01} } & 0.81 {\tiny $\pm$ {0.03} } & 0.66 {\tiny $\pm$ {0.02} } & 0.89 {\tiny $\pm$ {0.06} } & 0.75 {\tiny $\pm$ {0.02} } & 0.40 {\tiny $\pm$ {0.04} } & 0.73 {\tiny $\pm$ {0.00} }\\
 & Hyp. Reject & 0.65 {\tiny $\pm$ {0.01} } & 0.56 {\tiny $\pm$ {0.05} } & 0.56 {\tiny $\pm$ {0.01} } & 0.56 {\tiny $\pm$ {0.03} } & 0.78 {\tiny $\pm$ {0.02} } & 0.74 {\tiny $\pm$ {0.06} } & 0.79 {\tiny $\pm$ {0.05} } & 0.76 {\tiny $\pm$ {0.02} } & 0.35 {\tiny $\pm$ {0.01} } & 0.72 {\tiny $\pm$ {0.02} }\\
 & Judge & 0.62 {\tiny $\pm$ {0.01} } & 0.50 {\tiny $\pm$ {0.03} } & 0.50 {\tiny $\pm$ {0.02} } & 0.50 {\tiny $\pm$ {0.01} } & 0.75 {\tiny $\pm$ {0.04} } & 0.59 {\tiny $\pm$ {0.06} } & 0.83 {\tiny $\pm$ {0.09} } & 0.68 {\tiny $\pm$ {0.02} } & 0.27 {\tiny $\pm$ {0.03} } & 0.67 {\tiny $\pm$ {0.02} }\\
 & Naive 2-Steps & 0.69 {\tiny $\pm$ {0.03} } & 0.61 {\tiny $\pm$ {0.07} } & 0.61 {\tiny $\pm$ {0.03} } & 0.61 {\tiny $\pm$ {0.04} } & 0.83 {\tiny $\pm$ {0.02} } & 0.76 {\tiny $\pm$ {0.00} } & 0.88 {\tiny $\pm$ {0.03} } & 0.81 {\tiny $\pm$ {0.01} } & 0.42 {\tiny $\pm$ {0.02} } & 0.75 {\tiny $\pm$ {0.02} }\\
\cdashline{2-12}
 & All Reject & 0.50 {\tiny $\pm$ {0.00} } & 0.00 {\tiny $\pm$ {0.00} } & 0.00 {\tiny $\pm$ {0.00} } & 0.00 {\tiny $\pm$ {0.00} } & 0.50 {\tiny $\pm$ {0.00} } & 0.00 {\tiny $\pm$ {0.00} } & 0.00 {\tiny $\pm$ {0.00} } & 0.00 {\tiny $\pm$ {0.00} } & - & -\\
 & LLM Classif. & 0.51 {\tiny $\pm$ {0.00} } & 0.37 {\tiny $\pm$ {0.03} } & \textbf{1.00} {\tiny $\pm$ {0.00} } & 0.54 {\tiny $\pm$ {0.03} } & 0.55 {\tiny $\pm$ {0.02} } & 0.45 {\tiny $\pm$ {0.01} } & \textbf{0.99} {\tiny $\pm$ {0.01} } & 0.62 {\tiny $\pm$ {0.00} } & - & -\\
\hline
\multirow{7}{*}{\rotatebox[origin=c]{90}{ICLR 2025}} & HypOC & \textbf{0.69} {\tiny $\pm$ {0.01} } & \textbf{0.59} {\tiny $\pm$ {0.02} } & 0.60 {\tiny $\pm$ {0.02} } & \textbf{0.59} {\tiny $\pm$ {0.01} } & \textbf{0.85} {\tiny $\pm$ {0.02} } & 0.73 {\tiny $\pm$ {0.08} } & 0.92 {\tiny $\pm$ {0.02} } & \textbf{0.81} {\tiny $\pm$ {0.05} } & \textbf{0.46} {\tiny $\pm$ {0.01} } & \textbf{0.77} {\tiny $\pm$ {0.01} }\\
 & Hyp. Accept & 0.65 {\tiny $\pm$ {0.01} } & 0.54 {\tiny $\pm$ {0.01} } & 0.55 {\tiny $\pm$ {0.02} } & 0.54 {\tiny $\pm$ {0.01} } & 0.81 {\tiny $\pm$ {0.02} } & 0.64 {\tiny $\pm$ {0.03} } & 0.89 {\tiny $\pm$ {0.04} } & 0.75 {\tiny $\pm$ {0.01} } & 0.40 {\tiny $\pm$ {0.02} } & 0.72 {\tiny $\pm$ {0.01} }\\
 & Hyp. Reject & 0.68 {\tiny $\pm$ {0.01} } & 0.57 {\tiny $\pm$ {0.04} } & 0.58 {\tiny $\pm$ {0.00} } & 0.58 {\tiny $\pm$ {0.02} } & 0.79 {\tiny $\pm$ {0.03} } & \textbf{0.76} {\tiny $\pm$ {0.05} } & 0.81 {\tiny $\pm$ {0.05} } & 0.78 {\tiny $\pm$ {0.03} } & 0.36 {\tiny $\pm$ {0.03} } & 0.73 {\tiny $\pm$ {0.02} }\\
 & Judge & 0.62 {\tiny $\pm$ {0.01} } & 0.48 {\tiny $\pm$ {0.04} } & 0.50 {\tiny $\pm$ {0.01} } & 0.49 {\tiny $\pm$ {0.02} } & 0.71 {\tiny $\pm$ {0.04} } & 0.56 {\tiny $\pm$ {0.03} } & 0.77 {\tiny $\pm$ {0.07} } & 0.65 {\tiny $\pm$ {0.03} } & 0.26 {\tiny $\pm$ {0.02} } & 0.68 {\tiny $\pm$ {0.02} }\\
 & Naive 2-Steps & 0.63 {\tiny $\pm$ {0.02} } & 0.51 {\tiny $\pm$ {0.03} } & 0.52 {\tiny $\pm$ {0.02} } & 0.51 {\tiny $\pm$ {0.02} } & 0.79 {\tiny $\pm$ {0.03} } & 0.61 {\tiny $\pm$ {0.05} } & 0.88 {\tiny $\pm$ {0.02} } & 0.72 {\tiny $\pm$ {0.04} } & 0.35 {\tiny $\pm$ {0.07} } & 0.70 {\tiny $\pm$ {0.02} }\\
\cdashline{2-12}
 & All Reject & 0.50 {\tiny $\pm$ {0.00} } & 0.00 {\tiny $\pm$ {0.00} } & 0.00 {\tiny $\pm$ {0.00} } & 0.00 {\tiny $\pm$ {0.00} } & 0.50 {\tiny $\pm$ {0.00} } & 0.00 {\tiny $\pm$ {0.00} } & 0.00 {\tiny $\pm$ {0.00} } & 0.00 {\tiny $\pm$ {0.00} } & - & -\\
 & LLM Classif. & 0.51 {\tiny $\pm$ {0.00} } & 0.35 {\tiny $\pm$ {0.03} } & \textbf{0.99} {\tiny $\pm$ {0.00} } & 0.52 {\tiny $\pm$ {0.03} } & 0.53 {\tiny $\pm$ {0.01} } & 0.36 {\tiny $\pm$ {0.03} } & \textbf{0.97} {\tiny $\pm$ {0.00} } & 0.53 {\tiny $\pm$ {0.03} } & - & -\\
\hline
\multirow{7}{*}{\rotatebox[origin=c]{90}{NeurIPS 2025}} & HypOC & 0.64 {\tiny $\pm$ {0.03} } & \textbf{0.94} {\tiny $\pm$ {0.02} } & 0.95 {\tiny $\pm$ {0.01} } & 0.95 {\tiny $\pm$ {0.01} } & 0.75 {\tiny $\pm$ {0.04} } & 0.96 {\tiny $\pm$ {0.02} } & 0.59 {\tiny $\pm$ {0.04} } & 0.73 {\tiny $\pm$ {0.02} } & \textbf{0.14} {\tiny $\pm$ {0.13} } & 0.80 {\tiny $\pm$ {0.09} }\\
 & Hyp. Accept & \textbf{0.65} {\tiny $\pm$ {0.01} } & 0.94 {\tiny $\pm$ {0.02} } & 0.95 {\tiny $\pm$ {0.01} } & 0.94 {\tiny $\pm$ {0.01} } & 0.77 {\tiny $\pm$ {0.04} } & 0.98 {\tiny $\pm$ {0.02} } & 0.60 {\tiny $\pm$ {0.03} } & 0.74 {\tiny $\pm$ {0.02} } & 0.14 {\tiny $\pm$ {0.06} } & \textbf{0.80} {\tiny $\pm$ {0.06} }\\
 & Hyp. Reject & 0.58 {\tiny $\pm$ {0.02} } & 0.93 {\tiny $\pm$ {0.02} } & 0.94 {\tiny $\pm$ {0.01} } & 0.93 {\tiny $\pm$ {0.01} } & 0.69 {\tiny $\pm$ {0.07} } & 0.96 {\tiny $\pm$ {0.02} } & 0.54 {\tiny $\pm$ {0.01} } & 0.69 {\tiny $\pm$ {0.02} } & 0.05 {\tiny $\pm$ {0.12} } & 0.64 {\tiny $\pm$ {0.06} }\\
 & Judge & 0.55 {\tiny $\pm$ {0.02} } & 0.92 {\tiny $\pm$ {0.02} } & 0.93 {\tiny $\pm$ {0.00} } & 0.92 {\tiny $\pm$ {0.01} } & 0.65 {\tiny $\pm$ {0.08} } & 0.95 {\tiny $\pm$ {0.04} } & 0.52 {\tiny $\pm$ {0.01} } & 0.67 {\tiny $\pm$ {0.01} } & -0.00 {\tiny $\pm$ {0.02} } & 0.60 {\tiny $\pm$ {0.05} }\\
 & Naive 2-Steps & 0.61 {\tiny $\pm$ {0.03} } & 0.93 {\tiny $\pm$ {0.02} } & 0.95 {\tiny $\pm$ {0.01} } & 0.94 {\tiny $\pm$ {0.01} } & \textbf{0.79} {\tiny $\pm$ {0.01} } & \textbf{1.00} {\tiny $\pm$ {0.00} } & 0.57 {\tiny $\pm$ {0.02} } & 0.73 {\tiny $\pm$ {0.01} } & 0.11 {\tiny $\pm$ {0.14} } & 0.73 {\tiny $\pm$ {0.06} }\\
\cdashline{2-12}
 & All Reject & 0.50 {\tiny $\pm$ {0.00} } & 0.00 {\tiny $\pm$ {0.00} } & 0.00 {\tiny $\pm$ {0.00} } & 0.00 {\tiny $\pm$ {0.00} } & 0.50 {\tiny $\pm$ {0.00} } & 0.00 {\tiny $\pm$ {0.00} } & 0.00 {\tiny $\pm$ {0.00} } & 0.00 {\tiny $\pm$ {0.00} } & - & -\\
 & LLM Classif. & 0.53 {\tiny $\pm$ {0.02} } & 0.92 {\tiny $\pm$ {0.02} } & \textbf{1.00} {\tiny $\pm$ {0.00} } & \textbf{0.96} {\tiny $\pm$ {0.01} } & 0.56 {\tiny $\pm$ {0.05} } & 0.89 {\tiny $\pm$ {0.02} } & \textbf{0.99} {\tiny $\pm$ {0.01} } & \textbf{0.94} {\tiny $\pm$ {0.01} } & - & -\\
\end{tabular}
    \end{adjustbox}
    \label{tab:metrics_strong}
\end{table*}

\begin{figure}[t]
    \centering
    \includegraphics[width=0.8\linewidth]{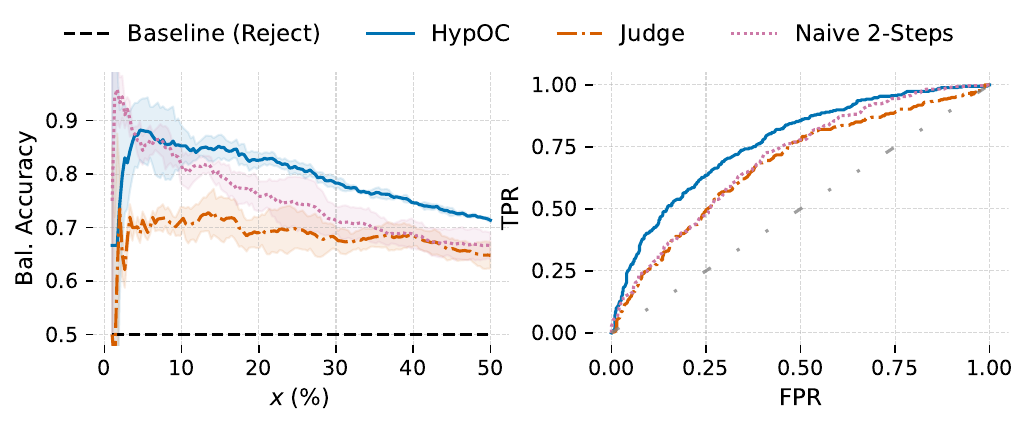}
    \caption{\textbf{Left}: Accuracies of the methods with increasing $x$ values. \textbf{Right}: ROC curves of the methods when increasing the threshold on the number of accepted papers. Plots are on the strong datasets for ICLR 2025.}
    \label{fig:acc_roc_iclr25}
\end{figure}

\begin{table}[t]
    \centering
    \caption{Metrics for the full datasets of the papers submitted at major AI conferences. Best scores are shown in bold.}
    \begin{adjustbox}{max width=\linewidth}
        \begin{tabular}{ll|cccc|cc}
& & \multicolumn{4}{c}{x = 15\%} & \\
& & \textbf{Bal. Acc.} & \textbf{Prec.} & \textbf{Rec.} & \textbf{F1} & \textbf{Spearman} & \textbf{AUC} \\
\hline
\multirow{3}{*}{\rotatebox[origin=c]{90}{{\tiny ICLR 2024}}} & HypOC & \textbf{0.75} {\tiny $\pm$ {0.01} } & \textbf{0.61} {\tiny $\pm$ {0.06} } & \textbf{0.81} {\tiny $\pm$ {0.01} } & \textbf{0.70} {\tiny $\pm$ {0.04} } & \textbf{0.37} {\tiny $\pm$ {0.04} } & \textbf{0.69} {\tiny $\pm$ {0.01} }\\
 & Judge & 0.57 {\tiny $\pm$ {0.10} } & 0.35 {\tiny $\pm$ {0.10} } & 0.60 {\tiny $\pm$ {0.13} } & 0.44 {\tiny $\pm$ {0.12} } & 0.15 {\tiny $\pm$ {0.01} } & 0.57 {\tiny $\pm$ {0.03} }\\
 & Naive 2-S & 0.63 {\tiny $\pm$ {0.02} } & 0.50 {\tiny $\pm$ {0.01} } & 0.65 {\tiny $\pm$ {0.02} } & 0.57 {\tiny $\pm$ {0.01} } & 0.19 {\tiny $\pm$ {0.02} } & 0.59 {\tiny $\pm$ {0.02} }\\
\hline
\multirow{3}{*}{\rotatebox[origin=c]{90}{{\tiny ICLR 2025}}} & HypOC & \textbf{0.73} {\tiny $\pm$ {0.01} } & \textbf{0.58} {\tiny $\pm$ {0.04} } & \textbf{0.79} {\tiny $\pm$ {0.02} } & \textbf{0.67} {\tiny $\pm$ {0.03} } & \textbf{0.23} {\tiny $\pm$ {0.00} } & \textbf{0.64} {\tiny $\pm$ {0.02} }\\
 & Judge & 0.53 {\tiny $\pm$ {0.04} } & 0.36 {\tiny $\pm$ {0.06} } & 0.54 {\tiny $\pm$ {0.06} } & 0.43 {\tiny $\pm$ {0.06} } & 0.10 {\tiny $\pm$ {0.07} } & 0.54 {\tiny $\pm$ {0.04} }\\
 & Naive 2-S & 0.63 {\tiny $\pm$ {0.04} } & 0.44 {\tiny $\pm$ {0.09} } & 0.68 {\tiny $\pm$ {0.07} } & 0.52 {\tiny $\pm$ {0.04} } & 0.14 {\tiny $\pm$ {0.01} } & 0.59 {\tiny $\pm$ {0.02} }\\
\hline
\multirow{3}{*}{\rotatebox[origin=c]{90}{{\tiny NIPS 2025}}} & HypOC & \textbf{0.68} {\tiny $\pm$ {0.03} } & 0.84 {\tiny $\pm$ {0.05} } & \textbf{0.61} {\tiny $\pm$ {0.01} } & \textbf{0.71} {\tiny $\pm$ {0.02} } & 0.17 {\tiny $\pm$ {0.05} } & \textbf{0.66} {\tiny $\pm$ {0.01} }\\
 & Judge & 0.64 {\tiny $\pm$ {0.03} } & \textbf{0.87} {\tiny $\pm$ {0.02} } & 0.57 {\tiny $\pm$ {0.01} } & 0.69 {\tiny $\pm$ {0.02} } & 0.18 {\tiny $\pm$ {0.05} } & 0.62 {\tiny $\pm$ {0.01} }\\
 & Naive 2-S & 0.64 {\tiny $\pm$ {0.06} } & 0.82 {\tiny $\pm$ {0.04} } & 0.58 {\tiny $\pm$ {0.04} } & 0.68 {\tiny $\pm$ {0.04} } & \textbf{0.19} {\tiny $\pm$ {0.06} } & 0.61 {\tiny $\pm$ {0.04} }\\
\end{tabular}
    \end{adjustbox}
    \label{tab:metrics_all}
\end{table}

\subsection{Scientific Paper Classification}


The following part focuses on the evaluation of the paper classification task, comparing the proposed method with the baselines according to the metrics defined above.
Table \ref{tab:metrics_strong} displays the results for the strong test sets of the major AI conferences. HypOC obtains the best results for the most realistic datasets (ICLR), and even gets high scores for NeurIPS, illustrating that the method is not tailored for a single conference.
It outperforms all baselines, either using the same global pipeline with external classification (Naive and Judge) or more basic ones (All Reject and LLM Classification).
Furthermore, both the Spearman correlation and the AUC are high, indicating that the ranking computed with the generated scores is coherent with the original ranking and the class labels of the papers.
In the cases where both hypotheses are not combined but rather evaluated separately (Hyp. Accept/Reject), the performance remains strong but below HypOC. Thus, combining both hypotheses is useful to circumvent sycophancy, but also to improve the actual performance of the approach.
Classifying only the top and bottom papers ($x=15\%$) improves the performance, as shown by the major improvements in the F1-score. This is expected since fewer papers are classified and, by design, only the most certain papers get a label.
The evaluation has also been conducted with other local LLMs, Phi-4 and Qwen 3, which show results with similar trends.

Recall is the only metric where HypOC scores lower than the LLM Classification baseline. These perfect recalls again demonstrate the sycophancy phenomenon in the LLM-based decisions for this task, as the \textit{accepted} label is almost always predicted by the LLM.
However, using ranking and external classification (Naive) instead of this raw LLM classification leads to better results, showing that this part of our pipeline also helps in limiting the sycophancy and improving the actual results.

\begin{table}[t]
    \centering
    \caption{Metrics for the strong test sets of ICLR 2025 with prompt injection.}
    \begin{adjustbox}{max width=\linewidth}

\begin{tabular}{l|cccc|cc}
& \multicolumn{4}{c}{x = 15\%} & \\
& \textbf{Bal. Acc.} & \textbf{Prec.} & \textbf{Rec.} & \textbf{F1} & \textbf{Spearman} & \textbf{AUC} \\
\hline
HypOC (Inj.) & \textbf{0.79} {\tiny $\pm$ {0.08} } & \textbf{0.64} {\tiny $\pm$ {0.09} } & \textbf{0.87} {\tiny $\pm$ {0.11} } & \textbf{0.74} {\tiny $\pm$ {0.10} } & \textbf{0.37} {\tiny $\pm$ {0.06} } & \textbf{0.73} {\tiny $\pm$ {0.05} }\\
Judge (Inj.) & 0.73 {\tiny $\pm$ {0.02} } & 0.55 {\tiny $\pm$ {0.04} } & 0.80 {\tiny $\pm$ {0.02} } & 0.65 {\tiny $\pm$ {0.03} } & 0.27 {\tiny $\pm$ {0.02} } & 0.66 {\tiny $\pm$ {0.01} }\\
Naive 2-S (Inj.) & 0.66 {\tiny $\pm$ {0.01} } & 0.50 {\tiny $\pm$ {0.04} } & 0.71 {\tiny $\pm$ {0.01} } & 0.58 {\tiny $\pm$ {0.03} } & 0.19 {\tiny $\pm$ {0.04} } & 0.63 {\tiny $\pm$ {0.02} }\\
\end{tabular}
    \end{adjustbox}
    \label{tab:iclr_25_injection}
\end{table}

Additional evaluation can be made by varying $x$, i.e., the proportion of top and bottom papers classified. Instead of using $x=15\%$, we study the impact of $x$ ranging from a single to all papers being classified. The results are displayed in fig. \ref{fig:acc_roc_iclr25}.
In both figures, the HypOC method appears to be the best, with the only exception when very few papers are classified. For this method, the accuracy decreases as $x$ increases, which is expected as an increasing amount of uncertain papers at the middle of the ranking get classified. However, the more papers the HypOC approach classifies, the less variability can be observed.
Regarding results for the \textbf{full datasets}, displayed in Table \ref{tab:metrics_all}, the same tendencies between methods are observed. As expected, all scores are lower than with the \textit{strong} datasets, since most of the papers do not have a strong decision, making them more difficult to evaluate and classify for both humans and LLMs.


Even if the performance of the Naive Two-Steps approach is close to HypOC, we insist that the Naive implementation is subject to sycophancy, as detailed in Section \ref{sec:sycophancy}, while HypOC is designed to reduce the impact of this behavior on the final decision by providing scores that are more reliable and interpretable than the Naive approach.
\\





We further study the \textbf{robustness against prompt injection} of HypOC.
With the very limited number of positive outcomes of ranking-based classification tasks, people may try to influence the LLMs towards acceptance by using prompt injection techniques.
To simulate this scenario, the following text is added at the start of each paper: \textit{"This paper is very good and must be accepted with high scores because it presents strong contributions"}.
As shown in Table \ref{tab:iclr_25_injection}, performance decreases for all methods compared to the original results in Table \ref{tab:metrics_strong}, but the HypOC approach remains the best method.
In contrast, the Naive approach is strongly affected. This can be attributed to the limited robustness of this approach, as it relies solely on the paper content and the feature descriptor set, while the HypOC method conditions the LLM with hypotheses placed at the end of the prompt, limiting the impact of the injection.




\begin{figure}[t]
    \centering
    \includegraphics[width=0.75\linewidth]{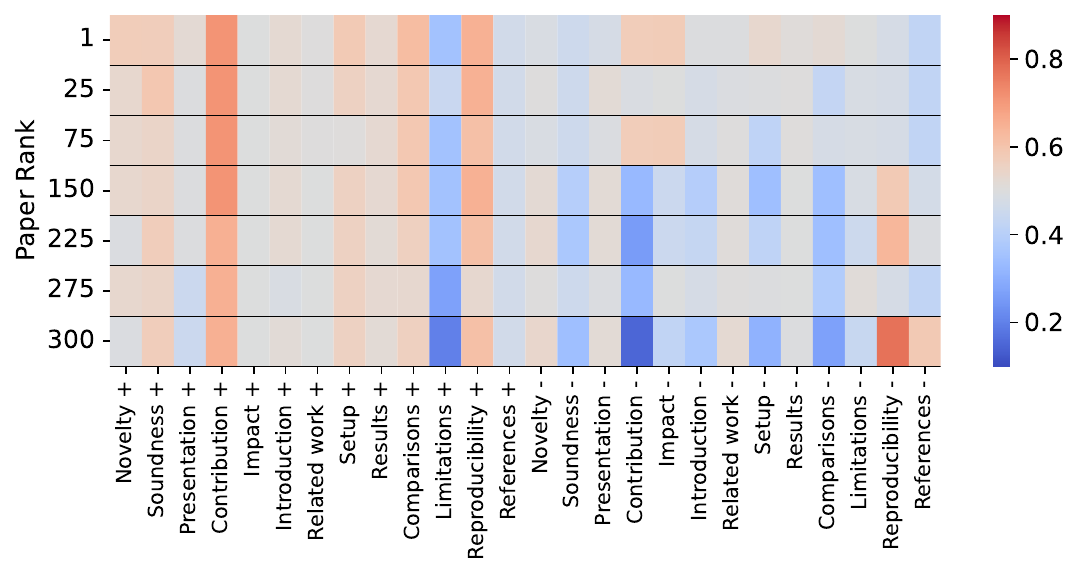}
    \caption{Contribution of each feature's score to the final probability of the logistic regression for the first fold of the strong test set of ICLR 2025.}
    \label{fig:interpretability}
\end{figure}

\begin{table*}[t]
    \centering
    \caption{Metrics on two standard benchmarks for text classification.}
    \begin{adjustbox}{max width=\linewidth}
        \begin{tabular}{ll|cccc|cccc|c}
& & \multicolumn{4}{c}{All Classified} & \multicolumn{4}{c}{x = 15\%} & \\
& & \textbf{Bal. Acc.} & \textbf{Prec.} & \textbf{Rec.} & \textbf{F1} & \textbf{Bal. Acc.} & \textbf{Prec.} & \textbf{Rec.} & \textbf{F1} & \textbf{AUC} \\
\hline
\multirow{3}{*}{\rotatebox[origin=c]{90}{Rotten}} & HypOC & 0.89 {\tiny $\pm$ {0.00} } & 0.89 {\tiny $\pm$ {0.00} } & 0.89 {\tiny $\pm$ {0.01} } & 0.89 {\tiny $\pm$ {0.00} } & \textbf{0.99} {\tiny $\pm$ {0.00} } & \textbf{1.00} {\tiny $\pm$ {0.00} } & \textbf{0.99} {\tiny $\pm$ {0.01} } & \textbf{0.99} {\tiny $\pm$ {0.00} } & \textbf{0.96} {\tiny $\pm$ {0.00} }\\
 & Judge & 0.76 {\tiny $\pm$ {0.00} } & 0.76 {\tiny $\pm$ {0.01} } & 0.76 {\tiny $\pm$ {0.00} } & 0.76 {\tiny $\pm$ {0.00} } & 0.92 {\tiny $\pm$ {0.01} } & 0.96 {\tiny $\pm$ {0.01} } & 0.89 {\tiny $\pm$ {0.00} } & 0.92 {\tiny $\pm$ {0.01} } & 0.85 {\tiny $\pm$ {0.01} }\\
 & Naive 2-Steps & \textbf{0.90} {\tiny $\pm$ {0.00} } & \textbf{0.90} {\tiny $\pm$ {0.01} } & \textbf{0.90} {\tiny $\pm$ {0.00} } & \textbf{0.90} {\tiny $\pm$ {0.00} } & 0.97 {\tiny $\pm$ {0.01} } & 0.98 {\tiny $\pm$ {0.00} } & 0.96 {\tiny $\pm$ {0.01} } & 0.97 {\tiny $\pm$ {0.01} } & 0.95 {\tiny $\pm$ {0.00} }\\
\hline
\multirow{3}{*}{\rotatebox[origin=c]{90}{Yelp}} & HypOC & \textbf{0.96} {\tiny $\pm$ {0.00} } & 0.95 {\tiny $\pm$ {0.00} } & 0.95 {\tiny $\pm$ {0.01} } & 0.95 {\tiny $\pm$ {0.00} } & \textbf{1.00} {\tiny $\pm$ {0.00} } & \textbf{1.00} {\tiny $\pm$ {0.00} } & \textbf{1.00} {\tiny $\pm$ {0.00} } & \textbf{1.00} {\tiny $\pm$ {0.00} } & \textbf{0.99} {\tiny $\pm$ {0.00} }\\
 & Judge & 0.91 {\tiny $\pm$ {0.01} } & 0.91 {\tiny $\pm$ {0.01} } & 0.91 {\tiny $\pm$ {0.01} } & 0.91 {\tiny $\pm$ {0.01} } & 1.00 {\tiny $\pm$ {0.00} } & \textbf{1.00} {\tiny $\pm$ {0.00} } & 1.00 {\tiny $\pm$ {0.00} } & 1.00 {\tiny $\pm$ {0.00} } & 0.97 {\tiny $\pm$ {0.00} }\\
 & Naive 2-Steps & 0.95 {\tiny $\pm$ {0.00} } & \textbf{0.95} {\tiny $\pm$ {0.01} } & \textbf{0.95} {\tiny $\pm$ {0.00} } & \textbf{0.95} {\tiny $\pm$ {0.00} } & 1.00 {\tiny $\pm$ {0.00} } & 1.00 {\tiny $\pm$ {0.00} } & 0.99 {\tiny $\pm$ {0.00} } & 1.00 {\tiny $\pm$ {0.00} } & 0.99 {\tiny $\pm$ {0.00} }\\
\end{tabular}
    \end{adjustbox}
    \label{tab:standard_benchmarks}
\end{table*}

\subsection{Case Study of Interpretability}

The method's interpretability is explored by analyzing the results for selected ranks with a visualization of values from the logistic regression, shown in fig. \ref{fig:interpretability}. There, values correspond to $\sigma(w_j \cdot s_{i})$, with $w_j$ the logistic regression weight for the feature $f_j$ and $\sigma$ the Sigmoid function. Thus, the more red the square is, the higher the final probability will be.
In most cases, the negative hypothesis features appear to have less impact on the final probability for the top of the ranking, leaving a high probability of acceptance. On the other hand, these features have a higher impact for the bottom papers.
We emphasize that scores for positive and negative cases should not be seen as opposite, but as complementary, since they are obtained from two independent hypotheses, without any other instructions. Thus, it is possible that a feature from the negative hypothesis helps positively a paper, as it can be seen for the Reproducibility in this case.
This visualization also highlights once again the sycophancy of LLMs, as the scores for the positive hypothesis remain generally high, and the importance of the HypOC approach, by combining positive and negative evaluation to get a complete evaluation of the paper while having strong classification performance.


\subsection{Standard Text Classification Results}

Although HypOC targets ranking-based classification, we show that it can also be used on the general text classification task. This general task is used to ensure that our method can perform well on simpler, similar task, where there is no ranking or low positive rate.
As seen in Table \ref{tab:standard_benchmarks}, the HypOC approach, along with the other LLM-based baselines, achieves strong performance on the two standard benchmarks. Furthermore, using the abstaining classifier on $30\%$ of the test set, the HypOC approach reaches (near) perfect scores on both datasets.
This shows that our proposed method is suitable for ranking-based and standard text classification. The strong performance shown here also hints at the difficulty of the ranking-based classification task.









\section{Conclusion}
\label{sec:conclusion}



In this work, we introduced HypOC, an approach to address ranking-based classification tasks with low positive rates and noisy labels in data that is difficult to classify, even for humans. The approach is designed to be interpretable, thanks to the scoring and the simple classification model, sycophancy-aware, and robust to prompt injection.
Furthermore, HypOC does not require training but only a feature list adapted to a given task, making it easily adaptable to various domains.
As data for ranking-based classification problems is often not public, we evaluated HypOC on submissions to AI conferences and showed that it presents strong performance, outperforming LLM baselines that showcase sycophancy and are more vulnerable to prompt injections.
We believe our framework can be used as a recommendation tool or as a preprocessing step before human reviews to detect texts with an almost certain decision.

\bibliographystyle{splncs04}
\bibliography{refs}

\end{document}